\documentclass{article}

\usepackage[preprint]{neurips_2026}
\usepackage{multirow}
\usepackage{xcolor}

\usepackage[utf8]{inputenc} 
\usepackage[T1]{fontenc}    
\usepackage{hyperref}       
\usepackage{url}            
\usepackage{booktabs}       
\usepackage{amsfonts}       
\usepackage{nicefrac}       
\usepackage{microtype}      
\usepackage{xcolor}         

\usepackage { wrapfig }
\usepackage{graphicx}

\title{Structure Preserving Neural Networks for Nambu-Poisson Dynamics
}

\usepackage{authblk}

\author[1,2]{Jay Dhesi}
\author[3,4]{Takaharu Yaguchi}
\author[1]{Carola-Bibiane Sch\"onlieb}
\affil[1]{Department of Applied Mathematics and Theoretical Physics, University of Cambridge}
\affil[2]{Department of Pure Mathematics and Mathematical Statistics, University of Cambridge}
\affil[3]{Institute of Mathematics for Industry, Kyushu University}
\affil[4]{RIKEN Center for Advanced Intelligence Project}
\affil[ ]{\texttt{jd2087@cam.ac.uk, yaguchi@imi.kyushu-u.ac.jp, cbs31@cam.ac.uk}}

\usepackage[dvipsnames]{xcolor}
\usepackage{amsmath}

\PassOptionsToPackage{numbers,sort&compress}{natbib}

\newtheorem{theorem}{Theorem}

\begin{document}

\maketitle

\begin{abstract}
Nambu mechanics is a generalisation of Hamiltonian dynamics in which the binary Poisson bracket is replaced by an $n$-ary antisymmetric bracket generated by $n-1$ Hamiltonians simultaneously. This provides a natural geometric language for conservative systems with multiple first integrals, including rigid-body motion, and dynamics constrained to invariant level sets. Substantial recent work has produced geometric-structure-preserving neural architectures for Hamiltonian and Poisson systems. These methods, however, remain confined to binary bracket structures and single Hamiltonians. In this work, we introduce a neural framework for learning regular Nambu-Poisson structures from state-velocity data in general coordinate systems. Enforcing the defining identities of a Nambu bracket directly at the architecture level is difficult; we sidestep this by exploiting the fact that regular Nambu tensors admit a local canonical form reducible to a Jacobian determinant, and parameterise the canonicalising coordinate transformation. The resulting model preserves the Nambu structure and conserves all $n-1$ learned Hamiltonians exactly by construction. Empirically, this multi-Hamiltonian inductive bias substantially improves long-time conservation and rollout stability, and the higher-order bracket gives the model access to dynamics on compact, topologically nontrivial leaves that single chart Poisson methods cannot represent.
\end{abstract}


\section{Introduction}

Learning dynamical systems from data is challenging because physically faithful dynamics are rarely arbitrary vector fields. They often have a rich geometric structure: energies are conserved, trajectories remain on invariant sets, and the flow may be constrained by symmetries or bracket identities. Neural ordinary differential equations \citep{chen2018neural} provide a general model class for fitting instantaneous velocities, but the generality means that there is no reason for such geometric structures to be enforced. As a result, learned trajectories may drift away from the energy surfaces or invariant manifolds on which true dynamics evolve. Structure preserving architectures address this by building the geometric constraints into the model class. Categorical examples include Hamiltonian Neural Networks \citep{greydanus2019hamiltonian} (HNNs), Lagrangian Neural Networks \citep{cranmer2020lagrangian} (LNNs), symplectic networks \citep{jin2020sympnets}, neural symplectic forms \citep{chen2021neural}, and Poisson Neural Networks (PNNs) \citep{jin2022learning}. Related work either learns the Poisson bracket directly while enforcing Jacobi-type constraints \citep{sipka2023direct} or assumes a known Lie-Poisson bracket and inherits Casimir conservation from it \citep{eldred2024liepoisson,eldred2025clpnets}. HNNs and LNNs learn scalar functions whose derivatives define the equations of motion. PNNs and their variants extend this idea to the Poisson regime, where the dynamics are generated by a Poisson bracket and a Hamiltonian \cite{jin2022learning}. These approaches show that learning the geometric objects which generate the dynamics can provide useful inductive biases for conservation, interpretability, and long term prediction.
\begin{figure}[h]
    \centering
    \includegraphics[width=\linewidth]{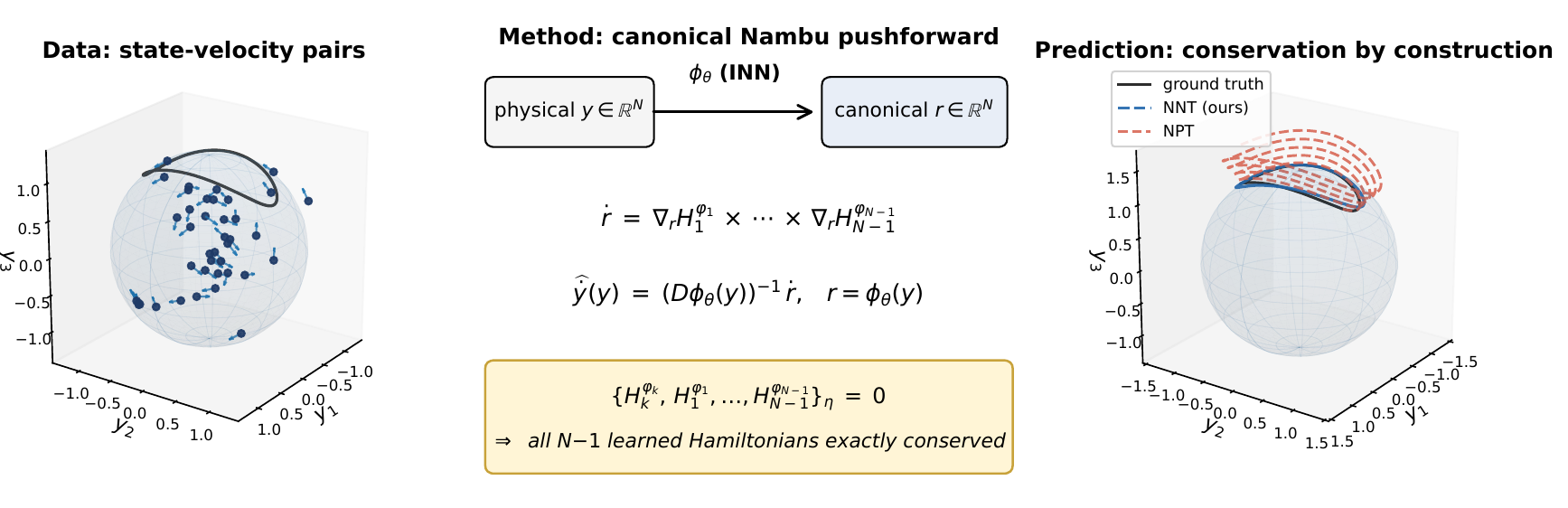}
    \caption{Overview of the proposed Neural Nambu Tensor (NNT), illustrated on the rigid body. \emph{(a)} The model is trained on state-velocity pairs $\{(y^{(m)}, \dot y^{(m)})\}$ from a regular Nambu system whose dynamics live on joint level sets of $N-1$ invariants. \emph{(b)} An invertible network $\phi_\theta$ maps $y$ to coordinates $r$ in which the Nambu tensor takes its canonical form; the predicted velocity is the pullback through $(D\phi_\theta)^{-1}$ of the generalised cross product of the gradients of the $N-1$ learned Hamiltonians, which by antisymmetry of the canonical bracket are exactly conserved along the learned flow. \emph{(c)} On a Casimir sphere, NNT remains on the level set by construction, while a Poisson-structured baseline (NPT) drifts off the sphere because its single-chart coordinate transform cannot globally accommodate the spherical level set.}
    \label{fig:mainfigure}
\end{figure}
The Poisson bracket, however is only the binary case of a broader hierarchy of geometric brackets. Nambu mechanics on a manifold generalises Hamiltonian dynamics by replacing the binary Poisson bracket with an $n$-ary antisymmetric bracket
\[
    \{F_1,\ldots,F_n\}_\eta
    =
    \eta(dF_1,\ldots,dF_n),
\]
where $\eta$ is an $n$-vector field satisfying the fundamental identity
\citep{nambu1973generalized,takhtajan1994foundation}, a generalisation of the Jacobi identity for Poisson brackets (the specifics of these identities do not matter for this work, as our method satisfies them by construction). Instead of being generated by a single Hamiltonian, a Nambu system is generated by $n-1$ Hamiltonians:
\[
    \dot F
    =
    \{F,H_1,\ldots,H_{n-1}\}_\eta .
\]
The Poisson formulation is recovered when $n = 2$, and the standard symplectic Hamiltonian formulation when the corresponding Poisson tensor is non-degenerate, which necessarily restricts the dynamics to an even-dimensional manifold. For $n\geq 3$ the Nambu formalism describes multi-Hamiltonian dynamics in which several quantities are conserved simultaneously by antisymmetry of the bracket. This makes Nambu dynamics a natural geometric language for systems with multiple first integrals, including rigid-body motion, conservative three-dimensional flows, and dynamics constrained to invariant level sets \citep{curtright2003classical,muller2014geometric,ho2016nambu,chandre2023classical}.  

Despite this close relationship with Hamiltonian and Poisson mechanics, Nambu structure has received comparatively little attention in machine learning contexts.  There is substantial literature on neural architectures that preserve canonical symplectic structure, learn Lagrangian dynamics, or parameterise Poisson brackets, but the analogous problem of learning an $n$-ary Nambu-Poisson structure from trajectory data remains unexplored. This gap is notable because Nambu geometry offers a direct mechanism for encoding multiple conserved quantities into the generator of the dynamics itself. Rather than learning a single Hamiltonian together with a binary bracket, one learns a higher-order bracket and a collection of Hamiltonians whose joint level sets dictate the flow.

In this work we close this gap. Our approach exploits a classical local canonical form result for regular Nambu tensors \citep{gautheron1996some,alekseevsky1996decomplosibility}, which guarantees that in suitable coordinates the Nambu tensor reduces to a Jacobian determinant. We parameterise the corresponding canonicalising coordinate transform with an invertible neural network and the $n-1$ Hamiltonians with scalar MLPs; the learned bracket is then the pushforward of a canonical Nambu bracket, so antisymmetry, the fundamental identity, and exact conservation of all $n-1$ Hamiltonians hold by construction rather than through penalty terms. A consequence of this construction is that invariants appearing as Casimirs of an underlying Poisson system can be promoted to Hamiltonians of a top-dimensional Nambu bracket on the ambient space, so dynamics on compact symplectic leaves - the joint Casimir level sets on which the Poisson flow lives, where no global Darboux chart exists (the obstruction faced by PNNs) - become representable as part of the
learned multi-Hamiltonian system (see Figure ~\ref{fig:mainfigure}).

\paragraph{Contributions.}
We introduce a neural framework for learning regular Nambu-Poisson
dynamics from state-velocity data. Our contributions are:

     \noindent
\textbf{First neural framework for Nambu mechanics.}
    To our knowledge, no existing neural architecture learns a regular Nambu-Poisson tensor from trajectory data. We close this gap with a coordinate-transform construction in which an invertible neural network parameterises the canonicalising map of a canonical Nambu structure and $n-1$ scalar MLPs play the role of Hamiltonians, allowing the dynamics to be learned in general (non-canonical) coordinates.

     \noindent
\textbf{Multi-Hamiltonian conservation by construction.}
    By antisymmetry of the Nambu bracket, the architecture exactly
    conserves all $n-1$ learned Hamiltonians along the learned flow. This embeds the full first-integral structure of maximally superintegrable systems into the generator of the dynamics - an inductive bias unavailable to Poisson architectures, which encode only the energy.

 \noindent
 \textbf{Dynamics on compact symplectic leaves.}
    For Poisson systems with non-trivial Casimirs, the top dimensional Nambu bracket promotes the Casimir to an additional Hamiltonian, so trajectories on compact leaves with non-trivial topology (e.g.\ spheres) are represented globally with a single coordinate transform - a regime that obstructs PNNs.

The remainder of the paper is organised as follows. Section~2 reviews related work in structure-preserving neural architectures and Nambu mechanics. Section~3 develops the geometric background, including introduction of the local canonical form theorem. Section~4 realises this in a neural architecture, and Section~5 reports numerical results against unconstrained and Poisson-structured baselines. Section~6 concludes.

\begin{table}[t]
\caption{%
  Comparison with other studies.
  \textsuperscript{$\dagger$}LPNets assume the Lie--Poisson bracket
  is known from the symmetry algebra rather than learned from data,
  and Casimir conservation follows from this assumed structure.%
}
\label{tab:comparison}
\centering
\small
\begin{tabular}{lcccccc}
\toprule
& NODE & HNN & PNN & DPNN & LPNets
& \textbf{NNT (ours)} \\
\midrule
Conservation by construction
  & $\times$ & $\checkmark$ & $\checkmark$
  & $\checkmark$ & $\checkmark$ & $\checkmark$ \\
Multiple conserved quantities
  & $\times$ & $\times$ & $\times$
  & $\times$ & $\checkmark^{\dagger}$ & $\checkmark$ \\
Non-canonical coordinates
  & $\times$ & $\times$ & $\checkmark$
  & $\checkmark$ & $\checkmark$ & $\checkmark$ \\
Bracket learned from data
  & $-$ & $-$ & $\checkmark$
  & $\checkmark$ & $\times^{\dagger}$ & $\checkmark$ \\
Higher-order ($n \geq 3$) bracket
  & $\times$ & $\times$ & $\times$
  & $\times$ & $\times$ & $\checkmark$ \\
Compact symplectic leaf topology
  & $\times$ & $\times$ & $\times$
  & $\times$ & $\checkmark^{\dagger}$ & $\checkmark$ \\
\bottomrule
\end{tabular}
\end{table}

\section{Related Work}

\paragraph{Data driven modelling of dynamical systems.}
A wide range of methods learn dynamical systems from data without imposing a specific geometric structure. Neural ordinary differential equations parameterise the vector field of an ODE directly with a neural 
network 
\citep{chen2018neural}. Operator and equation discovery methods, including dynamic mode decomposition, sparse identification of nonlinear dynamics, and physics-informed neural networks, provide alternative routes to learning continuous-time models or constrained solution maps \citep{schmid2010dynamic,brunton2016discovering,raissi2019physics}. Such approaches are broadly applicable, but they do not in general enforce conservation laws, invariant manifolds, or bracket identities. We are instead concerned with learning within a restricted geometric model class, so that the learned vector field satisfies the relevant Nambu-Poisson structure by construction.

\paragraph{Structure preserving learning.}
Closely connected ideas from machine learning and geometric numerical integration have produced a rich family of structure-preserving architectures. Hamiltonian Neural Networks learn a scalar Hamiltonian and generate the vector field through the canonical Hamiltonian equations \citep{greydanus2019hamiltonian}, while Lagrangian Neural Networks learn a Lagrangian and derive dynamics through the Euler-Lagrange equations \citep{cranmer2020lagrangian}. Other approaches learn discrete or time-stepping maps that preserve geometric structure, such as symplectic neural networks and learned Hamiltonian systems integrated with symplectic or variational integrators \citep{jin2020sympnets,offen2022symplectic}.

Neural Symplectic Forms (NSF) are particularly close to our work in spirit \citep{chen2021neural}. Rather than assuming the canonical symplectic form and learning only a scalar Hamiltonian, NSF 
parameterises a $1$-form whose exterior derivative defines the symplectic $2$-form, allowing symplectic systems in arbitrary (non-Darboux) coordinates to be represented.  The model is trained directly on state-velocity pairs $(y, \dot y)$ and jointly learns the geometric structure that generates the flow together with the conserved Hamiltonian. We adopt the same data modality and the same methodological commitment. In particular, we explicitly learn the geometric object generating the dynamics rather than treating that structure as fixed and known. Where NSF learns the symplectic $2$-form, we learn its contravariant counterpart, the Poisson bivector, and its higher-order generalisation, the Nambu $n$-vector field, together with the $n-1$ Hamiltonians that drive the flow. This parallel motivates our naming convention - Neural Poisson Tensor (NPT) and Neural Nambu Tensor (NNT) - in Section~\ref{sec:method}.

\paragraph{Poisson learning.} Poisson systems generalise canonical Hamiltonian mechanics by replacing the constant symplectic matrix with a state-dependent Poisson tensor. Learning such systems is difficult because the tensor must be skew-symmetric and satisfy the Jacobi identity. Poisson Neural Networks address this by using a learned coordinate transformation motivated by Darboux-type normal forms, thereby avoiding direct parameterisation of an arbitrary constrained tensor field \citep{jin2022learning}. Other Poisson structured models either learn the Poisson tensor more directly while enforcing its defining constraints, or assume additional algebraic structure such as a known Lie-Poisson bracket \citep{sipka2023direct, eldred2024liepoisson,eldred2025clpnets}. These methods are closest to ours in their use of bracket structure, but they remain within binary Poisson geometry: the dynamics are generated by one Hamiltonian and a binary bracket. In contrast, our model learns a higher order Nambu-Poisson structure together with multiple Hamiltonians.

\paragraph{Nambu-Poisson geometry} Nambu mechanics was introduced as a generalisation of Hamiltonian mechanics in which the binary Poisson bracket is replaced by an $n$-ary antisymmetric bracket \citep{nambu1973generalized}. The geometric theory was later formalised through the fundamental identity and the description of Nambu dynamics by $n-1$ Hamiltonians \citep{takhtajan1994foundation}. This makes Nambu mechanics a natural language for systems with several conserved quantities, including the Euler top, conservative three-dimensional systems, and dynamics evolving on intersections of invariant level sets \citep{curtright2003classical, ho2016nambu, muller2014geometric,pandit1998generalized}. It is also closely related to Poisson systems with Casimirs: in suitable cases, a Casimir can be incorporated as an additional Hamiltonian in a Nambu representation, so that the invariant manifold is encoded directly in the generator of the dynamics \citep{chandre2023classical}. A key theorem underlying our construction is that regular Nambu-Poisson tensors admit a local canonical form. Around points where the tensor is non-vanishing, there exist adapted coordinates in which the Nambu tensor becomes a volume form $\partial_{x_1} \wedge \cdots  \wedge \partial_{x_n}$ and the bracket reduces to a Jacobian determinant \citep{gautheron1996some,alekseevsky1996decomplosibility}. To our knowledge, no existing neural architecture exploits this structure to learn Nambu-Poisson dynamics from data; we develop such an architecture in the remainder of the paper.

\section{Nambu Generalisation of Hamiltonian Dynamics}

In this section we give the theoretical background of Nambu dynamical
systems as an $n$-ary analogue to the binary Poisson bracket. We provide
a coordinate-free differential geometric definition, followed by
realisations in canonical and arbitrary coordinate systems.

Throughout, we let $M$ be a smooth manifold of dimension $N$, with
$T_sM$ the tangent space at $s\in M$, $TM$ the tangent bundle and
$\Gamma(TM)$ the space of smooth vector fields. More generally,
$\wedge^n TM$ denotes the $n$-th exterior power of the tangent bundle,
and $\Gamma(\wedge^n TM)$ its space of $n$-vector fields. We recall some
basic notions from differential geometry. A differential $1$-form
$\alpha$ on $M$ assigns to each $s \in M$ a linear map
$\alpha_s: T_sM \to \mathbb{R}$ smoothly in $s$. A differential $2$-form
$\beta$ assigns to each $s \in M$ a bilinear, antisymmetric map
$\beta_s : T_sM \times T_sM \to \mathbb{R}$ smoothly in $s$. A bivector
field $\Pi$ assigns to each $s \in M$ an antisymmetric bilinear map
$\Pi_s : T_s^*M \times T_s^*M \to \mathbb{R}$ smoothly in $s$. The
exterior derivative $d$ raises degree by one; in particular it sends a
smooth function $H \in C^\infty(M)$ to a $1$-form $dH$ measuring
infinitesimal change of $H$ in tangent directions.

A \emph{Nambu manifold} of order $n$ is a pair $(M, \eta)$ where
$\eta \in \Gamma(\wedge^n TM)$ is an $n$-vector field whose induced
$n$-ary bracket
\[
  \{F_1, \ldots, F_n\}_\eta := \eta(dF_1, \ldots, dF_n)
\]
is $n$-linear, totally antisymmetric, and satisfies the
\emph{fundamental identity}, the generalisation of the Jacobi identity
for Poisson brackets. Given $n-1$ Hamiltonians
$H_1, \ldots, H_{n-1} \in C^\infty(M)$, the 
vector field
$X_{H_1,\ldots,H_{n-1}} \in \Gamma(TM)$ is defined by its action on
observables $f \in C^\infty(M)$ via
\[
  X_{H_1,\ldots,H_{n-1}}(f) = \{f, H_1, \ldots, H_{n-1}\}_\eta,
\]
and the dynamics on $M$ are $\dot s = X_{H_1,\ldots,H_{n-1}}(s)$.

Locally, $\eta$ can be represented in coordinates by a totally
antisymmetric order-$n$ tensor $A(x)$ with entries
$A^{i_1\cdots i_n}(x) := \eta(dx^{i_1}, \ldots, dx^{i_n})$. In these
coordinates the Nambu bracket is
\[
  \{F_1,\ldots,F_n\}_\eta
  =
  \sum_{i_1,\ldots,i_n=1}^N
  A^{i_1\cdots i_n}(x)
  \frac{\partial F_1}{\partial x^{i_1}}
  \cdots
  \frac{\partial F_n}{\partial x^{i_n}},
\]
and the Nambu dynamics are
\[
  \dot x^i
  =
  \{x^i, H_1, \ldots, H_{n-1}\}_\eta
  =
  \sum_{j_1,\ldots,j_{n-1}=1}^N
  A^{i j_1\cdots j_{n-1}}(x)
  \frac{\partial H_1}{\partial x^{j_1}}
  \cdots
  \frac{\partial H_{n-1}}{\partial x^{j_{n-1}}}.
\]

\begin{theorem}[Local normal form \citep{gautheron1996some,alekseevsky1996decomplosibility}]
Let $(M,\eta)$ be a Nambu manifold of order $n \geq 3$, and let
$p \in M$ be a point at which $\eta$ is non-vanishing. Then in a
neighbourhood $U$ of $p$ there exist local coordinates
$  (r_1, \ldots, r_n, c_1, \ldots, c_{N-n})$
such that
$  \eta = \frac{\partial}{\partial r_1} \wedge \cdots \wedge \frac{\partial}{\partial r_n}.
$ 
Equivalently, for $F_1, \ldots, F_n \in C^\infty(U)$,
\[
  \{F_1, \ldots, F_n\}_\eta
  =
  \det\!\left(
    \frac{\partial F_a}{\partial r_b}
  \right)_{a,b=1}^n .
\]
The remaining coordinates $c_1, \ldots, c_{N-n}$ are transverse to the
Nambu dynamics and do not enter the bracket.
\end{theorem}

By the local normal form theorem, near any point where $\eta$ is
non-vanishing we may work in adapted local coordinates
$x = (r_1, \ldots, r_n, c_1, \ldots, c_{N-n})$. The components of the
canonical Nambu tensor
$\eta_{\text{can}}^n = \partial_{r_1} \wedge \cdots \wedge \partial_{r_n}$
are
\[
  A^{i_1 \cdots i_n}
  =
  \begin{cases}
    \varepsilon^{i_1 \cdots i_n}, & (i_1, \ldots, i_n) \text{ a permutation of } (1, \ldots, n), \\
    0, & \text{otherwise},
  \end{cases}
\]
where $\varepsilon^{i_1 \cdots i_n}$ is the order-$n$ Levi-Civita
symbol. Thus the bracket differentiates only in the $r$-directions and
is the Jacobian determinant
\[
  \{F_1, \ldots, F_n\}_{\eta_{\text{can}}^n}
  =
  \det\!\left[\frac{\partial F_a}{\partial r_b}\right]_{a,b=1}^n .
\]
The induced dynamics for Hamiltonians $H_1, \ldots, H_{n-1}$ are
\[
  \dot r_a
  =
  \{r_a, H_1, \ldots, H_{n-1}\}_{\eta_{\text{can}}^n},
  \quad a = 1, \ldots, n,
  \qquad
  \dot c_l = 0,
  \quad l = 1, \ldots, N-n.
\]
Each $H_k$ is conserved along the flow, since inserting it as both a
free argument and a Hamiltonian produces a repeated argument and the
bracket is totally antisymmetric. The transverse coordinates
$c_1, \ldots, c_{N-n}$ are also conserved by construction.

\paragraph{Pushforward of the canonical Nambu bracket.}
Let $\mathbf r = (r_1, \ldots, r_n, c_1, \ldots, c_{N-n})$ be canonical
coordinates with
$\eta_{\text{can}}^n = \partial_{r_1} \wedge \cdots \wedge \partial_{r_n}$,
and let $\psi : \mathbf r \mapsto \mathbf y$ be a diffeomorphism to
arbitrary coordinates $\mathbf y = (y_1, \ldots, y_N)$. The canonical
tensor pushes forward as
\[
  \psi_* \eta_{\text{can}}^n
  =
  \psi_* \partial_{r_1} \wedge \cdots \wedge \psi_* \partial_{r_n},
  \qquad
  \psi_* \partial_{r_i}
  =
  \sum_{j=1}^N \frac{\partial y_j}{\partial r_i} \partial_{y_j}.
\]
In coordinates,
\[
  \psi_* \eta_{\text{can}}^n
  =
  \sum_{1 \leq i_1 < \cdots < i_n \leq N}
  \det\!\left(
    \frac{\partial(y_{i_1}, \ldots, y_{i_n})}{\partial(r_1, \ldots, r_n)}
  \right)
  \partial_{y_{i_1}} \wedge \cdots \wedge \partial_{y_{i_n}},
\]
i.e.\ the components of $\psi_* \eta_{\text{can}}^n$ are the
$n \times n$ minors of the first $n$ columns of $D\psi$. Under this
diffeomorphism we have that
\[
  \{F_1, \ldots, F_n\}_{\psi_* \eta_{\text{can}}^n}(\mathbf y)
  =
  \{F_1 \circ \psi, \ldots, F_n \circ \psi\}_{\eta_{\text{can}}^n}\!\big(\psi^{-1}(\mathbf y)\big)
  =
  \det\!\left[
    \frac{\partial (F_a \circ \psi)}{\partial r_b}
  \right]_{a,b=1}^n \!\!\bigg|_{\mathbf r = \psi^{-1}(\mathbf y)}.
\]
In the top-dimensional case $n = N$, only one minor survives and this
reduces to
\[
  \psi_* \eta_{\text{can}}^N
  =
  \det(D\psi) \, \partial_{y_1} \wedge \cdots \wedge \partial_{y_N},
\]
so the bracket in $\mathbf y$ coordinates is $\det(D\psi)$ times the
Jacobian determinant of $(F_1, \ldots, F_N)$ with respect to $\mathbf y$.

\section{Method}
\label{sec:method}

Motivated by the local canonical form theorem, we model the observed
vector field as a coordinate transform of a canonical Nambu system. Let
$
  \mathcal D = \{(\mathbf y^{(m)}, \dot{\mathbf y}^{(m)})\}_{m=1}^M
$
be observations of states and velocities in physical coordinates
$\mathbf y \in \mathbb R^N$. We hypothesise that there exist canonical
coordinates $\mathbf r \in \mathbb R^N$, a diffeomorphism
$\psi : \mathbf r \mapsto \mathbf y$, and $n-1$ Hamiltonians
$H_1, \ldots, H_{n-1} : \mathbb R^N \to \mathbb R$ such that the data
are generated by the Hamiltonian flow of $\psi_* \eta_{\text{can}}^n$
with these Hamiltonians.

\paragraph{Architecture.}
We parameterise the canonicalising map by an invertible neural network
$\phi_\theta := \psi_\theta^{-1} : \mathbf y \mapsto \mathbf r$,
implemented as a composition of affine coupling layers, so that the
full map admits an explicit inverse $\psi_\theta = \phi_\theta^{-1}$.
The $n-1$ Hamiltonians are parameterised by scalar MLPs $H_k^{\varphi_k} : \mathbb R^N \to \mathbb R$, $k = 1, \ldots, n-1$, acting on the canonical coordinate $\mathbf r$. The Nambu order $n$ is a hyperparameter with $n \leq N$; we use $n = N$ in all experiments (see \emph{Choice of $n$} below). We refer to the resulting model as
the \emph{Neural Nambu Tensor} (NNT) in general, and the \emph{Neural Poisson Tensor} (NPT) in the binary bracket case. We note that the NPT is essentially the existing Poisson Neural Network \citep{jin2022learning} with the symplectic integrator composition removed.

\paragraph{Predicted dynamics.}
In canonical coordinates the Nambu tensor is
$\eta_{\text{can}}^n = \partial_{r_1} \wedge \cdots \wedge \partial_{r_n}$,
and the induced canonical vector field is
\[
  \dot r_i
  =
  \begin{cases}
    \displaystyle
    \sum_{j_1, \ldots, j_{n-1} = 1}^{n}
    \varepsilon^{i j_1 \cdots j_{n-1}}
    \frac{\partial H_1^{\varphi_1}}{\partial r_{j_1}}
    \cdots
    \frac{\partial H_{n-1}^{\varphi_{n-1}}}{\partial r_{j_{n-1}}},
    & i = 1, \ldots, n, \\[0.5em]
    0, & i = n+1, \ldots, N,
  \end{cases}
\]
which for the top-dimensional case $n = N$ is the generalised cross
product
$\dot{\mathbf r} = \nabla_{\mathbf r} H_1^{\varphi_1} \times \cdots
\times \nabla_{\mathbf r} H_{N-1}^{\varphi_{N-1}}$. Velocities transform
under $\psi_\theta$ by the chain rule, giving the predicted physical
velocity
\[
  \widehat{\dot{\mathbf y}}_{\theta, \varphi}(\mathbf y)
  =
  \big(D\phi_\theta(\mathbf y)\big)^{-1}\,
  \dot{\mathbf r}
  \,\big|_{\mathbf r = \phi_\theta(\mathbf y)}.
\]
In practice we obtain $\nabla_{\mathbf r} H_k^{\varphi_k}$ by
automatic differentiation, contract against $\varepsilon$ (or take the
cross product when $n = N$), and pull back through $D\phi_\theta$.

\paragraph{Loss.}
The model is trained by supervised vector-field matching:
\[
  \mathcal L(\theta, \varphi)
  =
  \frac{1}{M}
  \sum_{m=1}^M
  \left\|
    \dot{\mathbf y}^{(m)}
    -
    \widehat{\dot{\mathbf y}}_{\theta, \varphi}\!\big(\mathbf y^{(m)}\big)
  \right\|_2^2 .
\]
No regularisers or penalty terms enforcing antisymmetry, the fundamental
identity, or conservation are required, as these properties hold by
construction.

\paragraph{Conserved quantities.}
By antisymmetry of the canonical Nambu bracket, inserting $H_k^{\varphi_k}$
as both a free argument and a Hamiltonian produces a repeated argument,
so every learned Hamiltonian is exactly conserved along the canonical
flow:
\[
  \tfrac{d}{dt} H_k^{\varphi_k}(\mathbf r(t))
  =
  \{H_k^{\varphi_k}, H_1^{\varphi_1}, \ldots, H_{n-1}^{\varphi_{n-1}}\}_{\eta_{\text{can}}^n}
  = 0,
  \quad k = 1, \ldots, n-1.
\]
The transverse coordinates $r_{n+1}, \ldots, r_N$ are also conserved
since $\dot r_i = 0$ for $i > n$. In physical coordinates the
corresponding learned invariants are
\[
  \widetilde H_k(\mathbf y) = H_k^{\varphi_k}\!\big(\phi_\theta(\mathbf y)\big),
  \quad k = 1, \ldots, n-1,
  \qquad
  \widetilde C_l(\mathbf y) = \big(\phi_\theta(\mathbf y)\big)_{n+l},
  \quad l = 1, \ldots, N-n.
\]
The model therefore recovers the full collection of $N - 1$
functionally independent first integrals expected of a regular Nambu
system: $n - 1$ Hamiltonians and $N - n$ Casimir-like invariants.

\paragraph{Choice of $n$.}
Setting $n = N$ uses a top-dimensional bracket and represents all
$N - 1$ invariants as Hamiltonians; this is the regime used in our
experiments and is appropriate for maximally superintegrable systems.
Setting $n < N$ instead splits invariants between $n - 1$ Hamiltonians
and $N - n$ Casimir-like transverse coordinates, which is more
appropriate when only certain invariants are dynamical and others
define the ambient leaf structure. In the Poisson setting where the
Nambu bracket is generated by a Casimir together with the Poisson
Hamiltonian \citep{chandre2023classical}, the top-dimensional choice
$n = N$ promotes the Casimir to a Hamiltonian; this is the mechanism
by which our model represents Poisson dynamics on compact,
topologically non-trivial symplectic leaves, a regime in which no
single global Darboux chart exists
\citep{eldred2024liepoisson,eldred2025clpnets}.
\section{Numerical Examples}
We evaluate the Neural Nambu Tensor (NNT) on three Hamiltonian systems chosen to isolate the two structural advantages of the Nambu formulation: the ability to represent dynamics on compact, topologically nontrivial symplectic leaves, and the ability to encode multiple conserved quantities in the bracket itself. The \emph{rigid body} on $\mathfrak{so}(3)^*$ isolates the topological advantage in three dimensions; the \emph{Landau problem} in $\mathbb{R}^4$ isolates the multi-Hamiltonian advantage in a contractible phase space; and \emph{coupled spins} on $\mathfrak{so}(4)^*$ exercise both simultaneously in a six-dimensional Lie-Poisson setting.

\begin{figure}[t]
  \centering
  \includegraphics[width=\linewidth]{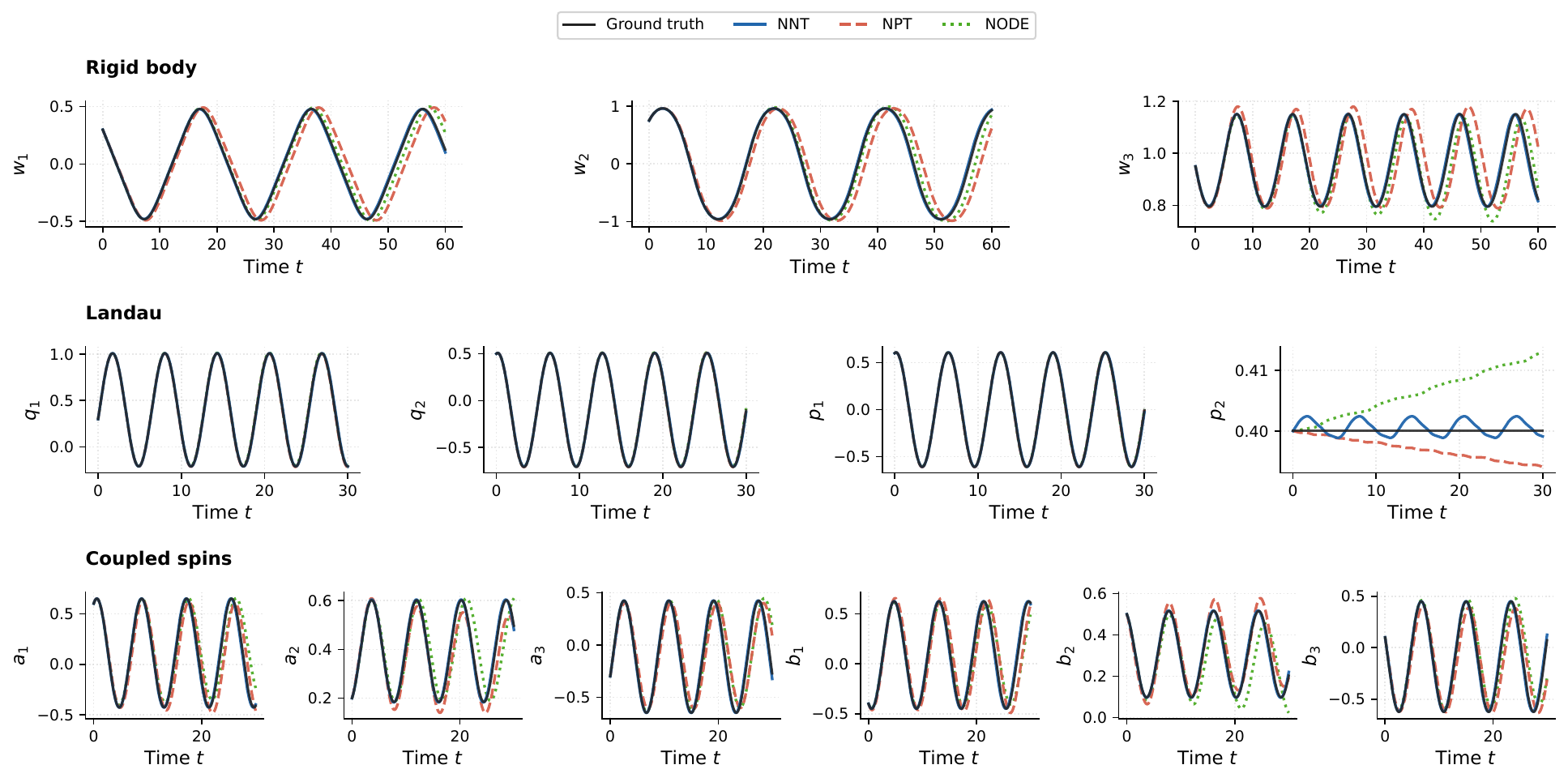}
  \caption{Coordinate-by-coordinate trajectories of the learned models
against ground truth, integrated by RK4 from one canonical initial
condition per system. \emph{Rows, top to bottom:} rigid body
($w_1,w_2,w_3$, horizon $T=60$); Landau ($q_1,q_2,p_1,p_2$, $T=30$);
coupled spins ($a_1,a_2,a_3,b_1,b_2,b_3$, $T=30$). NNT tracks ground
truth on every coordinate of every system. 
}
  \label{fig:trajectories}
  \vspace{-1em}
\end{figure}

\begin{figure}[t]
  \centering
  \includegraphics[width=\linewidth]{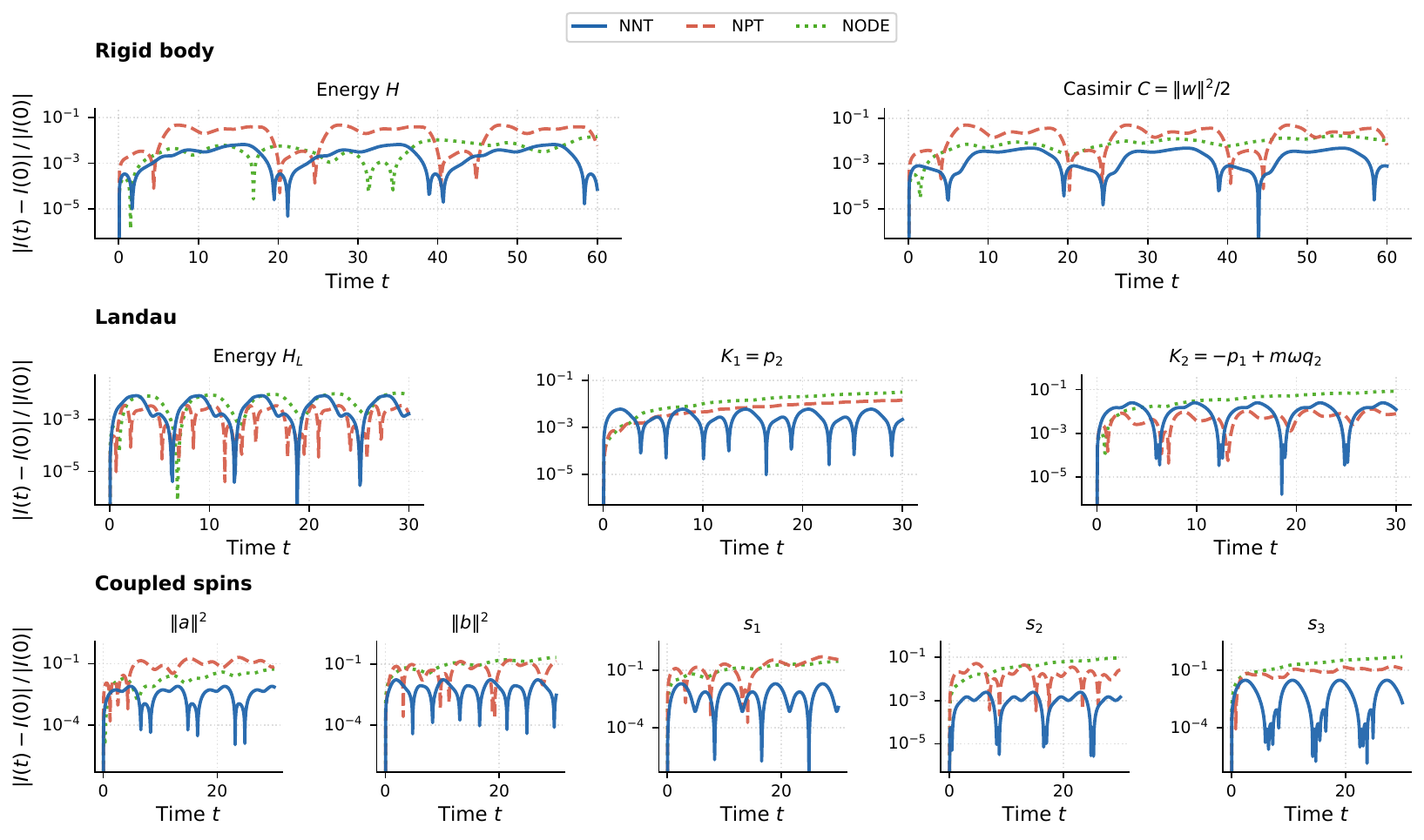}

\caption{Conserved quantity drift of $|I(t)-I(0)|/|I(0)|$ (semilog) of each invariant in Table~\ref{tab:results}, along single-IC RK4 rollouts. Additional information is provided in the supplementary material.}

\vspace{-1.5em}
  \label{fig:drift}
\end{figure}

\paragraph{Setup.}
For each system we fit NODE (an unconstrained MLP), NPT (a Poisson coordinate-transform baseline in the spirit of \citet{jin2022learning}, trained on state-velocity pairs at the maximal even rank of the phase space), and NNT (top-dimensional, $n=N$) to $5{,}000$ analytic state-velocity samples on $[-1,1]^N$. We report held-out vector-field MSE, $\tfrac{1}{M}\sum_m \|\dot y^{(m)} - \widehat{\dot y}(y^{(m)})\|^2$, and time-mean relative invariant drift $\overline{\Delta I} = \tfrac{1}{T}\!\int_0^T |I(y(t))-I(y(0))|/|I(y(0))|\,dt$ along $T=10$ RK4 rollouts, averaged over $20$ random initial conditions. Figures~\ref{fig:trajectories} and~\ref{fig:drift} use longer horizons to make baseline drift visible. Full architectural and training details are in Appendix~\ref{app:experimental}; code is available at \url{https://github.com/jdhesi/Nambu-Learning}.

\paragraph{Rigid body on $\mathfrak{so}(3)^*$} As Nambu observed in his original paper~\citep{nambu1973generalized}, the free rigid body is the prototype 3D Nambu system. In body angular-momentum coordinates $w \in \mathbb{R}^3$, the Euler equations $\dot w = w \times \nabla H(w)$ with $H(w) = \tfrac12\sum_i w_i^2/I_i$ are Hamiltonian for the $\mathfrak{so}(3)^*$ Lie-Poisson bracket $\{F,G\}(w) = -w\cdot(\nabla F\times\nabla G)$, with Casimir $C(w) = \tfrac12\|w\|^2$ whose level sets are spheres. The same dynamics admit the 3D Nambu form $\dot F = \{F, C, H\}_\eta$ with $\eta = \partial_{w_1}\wedge\partial_{w_2}\wedge\partial_{w_3}$. This experiment isolates the \textbf{topology} advantage: trajectories live on the compact leaf $S^2$, which admits no global Darboux chart. We use $I_1{=}1$, $I_2{=}2$, $I_3{=}3$. The topological obstruction shows up cleanly in Table~\ref{tab:results}: NPT's vector-field MSE is roughly three orders of magnitude above NNT's, and its Casimir drift is roughly a factor of ten larger - the single-chart Poisson representation cannot accommodate the spherical leaves globally. NNT, which lifts $C$ to a Hamiltonian of a top-dimensional Nambu bracket on $\mathbb{R}^3$, fits the vector field very well and conserves both $H$ and $C$ to under $0.5\%$ along the rollout.
\vspace{-5pt}
\paragraph{Landau problem in $\mathbb{R}^4$}
The Landau problem describes a non-relativistic charged particle of mass $m$ and charge $q$ in a uniform perpendicular magnetic field $B$. In canonical Landau-gauge coordinates $y = (q_1,q_2,p_1,p_2)$ with vector potential $A=(0,Bq_1)$, the Hamiltonian is $H_L(y) = \tfrac{1}{2m}[p_1^2 + (p_2 - m\omega q_1)^2]$ with $\omega = qB/(mc)$. As shown by~\citet{teugmen2004superintegrable}, the system is maximally superintegrable: in addition to $H_L$ the cyclotron-centre coordinates $K_1 = p_2$ and $K_2 = -p_1 + m\omega q_2$ are conserved, and their canonical Poisson brackets close on the centrally-extended Heisenberg-Weyl algebra $\{H_L,K_1\} = \{H_L,K_2\} = 0$, $\{K_1,K_2\} = -m\omega$. The dynamics admit the top-dimensional Nambu representation $\dot F = -(1/m\omega)\{F, H_L, K_1, K_2\}_{\eta_{\mathrm{can}}^4}$. We set $m=\omega=1$. Unlike the rigid body, $\mathbb{R}^4$ is contractible -- there is no topological obstruction to NPT -- but $K_1, K_2$ are \emph{not} Casimirs of the canonical Poisson bracket, so the Poisson formulation encodes $H_L$ but has no mechanism for the cyclotron-centre invariants. This experiment therefore isolates the \textbf{multi-Hamiltonian} advantage. The signature is visible in Fig.~\ref{fig:trajectories}, middle row: on $K_1 = p_2$, NPT drifts away monotonically while NNT remains pinned to a neighbourhood of the true value, since the $K_1$ direction is structural for NNT but not for NPT. Quantitatively, NPT's drift on $K_1$ is roughly an order of magnitude above NNT's (Table~\ref{tab:results}), and NNT also conserves $K_2$ several times better than either baseline. 
\vspace{-6pt}
\paragraph{Coupled spins on $\mathfrak{so}(4)^*$}
We consider two coupled angular momenta $a, b \in \mathbb{R}^3$ with state $y = (a,b) \in \mathbb{R}^6$ governed by the Heisenberg exchange Hamiltonian $H(a,b) = a\cdot b$ relative to the Lie-Poisson bracket on $\mathfrak{so}(4)^* \cong \mathfrak{so}(3)^* \oplus \mathfrak{so}(3)^*$ \citep{marsden1999introduction}, with equations of motion $\dot a = a\times b$, $\dot b = -a\times b$. The bracket has two Casimirs $\|a\|^2$ and $\|b\|^2$ whose joint level set is the compact symplectic leaf $S^2\times S^2$, and the diagonal $SO(3)$-symmetry of the Hamiltonian conserves the total angular momentum $s = a + b$ component-wise. The system is maximally superintegrable, with five functionally independent invariants $(\|a\|^2, \|b\|^2, s_1, s_2, s_3)$, and admits the top-dimensional Nambu representation $\dot F = -\tfrac14\{F, \|a\|^2, \|b\|^2, s_1, s_2, s_3\}_{\eta}$ on $\mathbb{R}^6$~\citep{teugmen2004superintegrable}. This experiment combines both advantages: the leaf is compact and topologically nontrivial, and there are non-Casimir invariants beyond the energy. The combination is severe for NPT, whose drift exceeds $50\%$ on every invariant within $T=10$ time units, with cross-IC standard deviations larger than the means - the orbit has effectively decoupled from the invariants. NNT keeps four of the five invariants under $1\%$ drift and the fifth under $5\%$, recovering the full superintegrable structure with a single coordinate transform. NODE attains the lowest VF MSE on this system but, lacking conservation by construction, accumulates several percent drift on each invariant.

\begin{table}[t]

\caption{Vector-field fit and time-mean relative invariant drift along $T=10$ RK4 rollouts. VF MSE: mean $\pm$ std across $10$ trained runs; drift columns: mean $\pm$ std across $20$ random initial conditions on the best-of-ten model. Drift slots $(I_1,\ldots,I_5)$ are system-specific: rigid body $(H,\,C{=}\tfrac12\|w\|^2)$; Landau $(H_L,\,K_1,\,K_2)$; coupled spins $(\|a\|^2,\,\|b\|^2,\,s_1,\,s_2,\,s_3)$ with $s=a+b$ (energy $H=a\cdot b$ is functionally dependent and omitted). Last column: number of invariants conserved by construction. Bold marks the best per system per metric.}
\label{tab:results}
\centering
\footnotesize
\setlength{\tabcolsep}{4pt}
\resizebox{\textwidth}{!}{%
\begin{tabular}{ll c ccccc c}
\toprule
System & Method
  & VF MSE $\downarrow$
  & $\overline{\Delta I_1}\,(\%)$
  & $\overline{\Delta I_2}\,(\%)$
  & $\overline{\Delta I_3}\,(\%)$
  & $\overline{\Delta I_4}\,(\%)$
  & $\overline{\Delta I_5}\,(\%)$
  & \# inv. $\uparrow$ \\
\midrule
\multirow{3}{*}{Rigid body}
  & NODE          &  3.94e-05\tiny{$\pm$ 1.1e-04 }          & 0.80 \tiny{$\pm$ 0.56 }          &  0.64 \tiny{$\pm$ 0.46}          & --- & --- & --- & 0 \\
  & NPT           &  8.40e-03\tiny{$\pm$ 1.3e-02 }          & 3.95 \tiny{$\pm$ 4.68 }          &  3.71 \tiny{$\pm$4.14 }          & --- & --- & --- & 1 \\
  & \textbf{NNT}  & \textbf{3.59e-06  \tiny{$\pm$ 2.4e-06}} & \textbf{ 0.26 \tiny{$\pm$ 0.20 }} & \textbf{ 0.30 \tiny{$\pm$ 0.16 }} & --- & --- & --- & \textbf{2} \\
\midrule
\multirow{3}{*}{Landau}
  & NODE          & 1.29e-05 \tiny{$\pm$1.9e-05} &  1.18\tiny{$\pm$1.57}          &  1.39\tiny{$\pm$1.16 }          & 4.08  \tiny{$\pm$6.64 }          & --- & --- & 0 \\
  & NPT           &  \textbf{9.43e-06\tiny{$\pm$1.4e-05}}          & 1.42  \tiny{$\pm$1.98 }          &  8.79\tiny{$\pm$14.73 }          &  5.10\tiny{$\pm$8.36}          & --- & --- & 1 \\
  & \textbf{NNT}  &  2.62e-05\tiny{$\pm$3.6e-05 }          & \textbf{ 0.72\tiny{$\pm$0.56 }} & \textbf{1.10 \tiny{$\pm$1.05 }} & \textbf{ 0.84\tiny{$\pm$ 0.69}} & --- & --- & \textbf{3} \\
\midrule
\multirow{3}{*}{Coupled spins}
  & NODE          &  \textbf{7.90e-05\tiny{$\pm$ 3.9e-05 }}         & 2.80 \tiny{$\pm$ 2.18}          &  3.54\tiny{$\pm$2.91 }          &  5.72\tiny{$\pm$13.40 }          &  6.40\tiny{$\pm$10.31 }   & 7.17 \tiny{$\pm$15.99 }          & 0 \\
  & NPT           &  8.00e-03\tiny{$\pm$ 1.5e-03}          &  125.45\tiny{$\pm$340.50 }          &  103.30\tiny{$\pm$265.12 }          & 59.96\tiny{$\pm$90.01 } &  177.50\tiny{$\pm$683.05 }          &  146.29\tiny{$\pm$487.69 }          & 1 \\
  & \textbf{NNT}  &  6.53e-04\tiny{$\pm$ 1.0e-03} & \textbf{ 0.35\tiny{$\pm$0.22 }} & \textbf{0.39 \tiny{$\pm$ 0.27}} &  \textbf{0.96\tiny{$\pm$1.67 }}          & \textbf{ 0.73\tiny{$\pm$1.37 }} & \textbf{ 4.27\tiny{$\pm$ 10.52}} & \textbf{5} \\
\bottomrule
\end{tabular}}
\end{table}

\section{Conclusion}
In this paper, we proposed the Neural Nambu Tensor (NNT), a neural framework for learning regular Nambu-Poisson structures from state-velocity data. The key ingredient is the local canonical form theorem for regular Nambu tensors which allows us to not have to directly account for the complicated PDE constraints given by the fundamental identity. We thus exploit the fact that in suitable coordinates the bracket reduces to a Jacobian determinant, so that the only learnable objects are the canonicalising coordinate transform and the $n-1$ Hamiltonians. In this way, antisymmetry, the fundamental identity, and exact conservation of all $n-1$ learned Hamiltonians hold by construction rather than through penalty terms.  Across three test systems NNT improves on Poisson-structured and unconstrained baselines on long-time invariant drift while recovering the full superintegrable structure of the most demanding example with a single coordinate transform.

\noindent
\textbf{Limitations.}
The construction relies on regularity of the underlying Nambu tensor, so the guarantees break down at points where $\eta$ vanishes. Moreover, the top-dimensional choice $n=N$ commits the model to representing $N-1$ functionally independent invariants. Together these assumptions restrict the natural domain of the method to maximally superintegrable systems and exclude Nambu structures with rank-deficient regions. Computationally, the generalised cross product requires $N$ $(N{-}1)\times(N{-}1)$ determinant evaluations per forward pass with an $O(N)$ pullback through $D\phi_\theta$, which scales poorly to high-dimensional phase spaces. Extending the framework to singular Nambu tensors and reducing the per-step cost of the cross product should be investigated in future work.

\bibliographystyle{plainnat}
\bibliography{references}

\appendix
\section{Experimental details}
\label{app:experimental}

\paragraph{Data.}
For every system we sample $5{,}000$ state-velocity pairs uniformly in $[-1,1]^N$ from the analytic vector field, with an $80/20$ train/test split.

\paragraph{Models.}
NODE directly parameterises the vector field with no geometric prior. NPT is a coordinate-transform Poisson baseline that inherits the Darboux-style construction of \citet{jin2022learning} but fits state-velocity data directly so that it shares the training protocol and data modality of NNT; it is given the maximal even rank consistent with its phase space ($\text{rank}=2$ for the rigid body, $\text{rank}=4$ for Landau and coupled spins) and therefore learns a single Hamiltonian. NNT learns an invertible canonicalising map together with $N{-}1$ scalar Hamiltonians whose generalised cross-product defines the canonical Nambu velocity.

\paragraph{Architectures.}
All three models use $\tanh$ activations and hidden width $200$, except for the INN coupling subnetworks in NPT and NNT, which have width $64$. NODE is a $2$-hidden-layer MLP; NPT and NNT use an INN of $8$ affine-coupling blocks, each with a $2$-hidden-layer subnetwork, and parameterise their Hamiltonian(s) by $2$-hidden-layer scalar MLPs.

\paragraph{Training.}
We use Adam at $\mathrm{lr}=10^{-3}$, batch size $256$, in float64 for $1000$ epochs, with no weight decay, gradient clipping, or learning-rate schedule. The supervised vector-field loss alone is used: no regularisers are needed, since the Nambu structure and the conservation of the $n-1$ Hamiltonians hold by construction. Each model is trained $10$ times from independent random initialisations. The VF MSE column of Table~\ref{tab:results} reports mean $\pm$ std across the ten runs; for the drift columns and for both figures we use the best-of-ten model on test VF MSE and report mean $\pm$ std across $20$ random initial conditions. All experiments were run on an NVIDIA RTX PRO 6000 Blackwell Server Edition on Google Colab.

\paragraph{Evaluation horizons.}
Figure~\ref{fig:trajectories} shows coordinate-by-coordinate trajectories from a canonical initial condition over a longer horizon, and Figure~\ref{fig:drift} resolves the integrand of $\overline{\Delta I}$ along the same longer rollouts; the time-mean of each curve over $[0,10]$ recovers the corresponding cell of Table~\ref{tab:results}, while the longer horizon makes drift in the baselines visible.

\section{Additional results}
\begin{figure}[h]
  \centering
  \includegraphics[width=\linewidth]{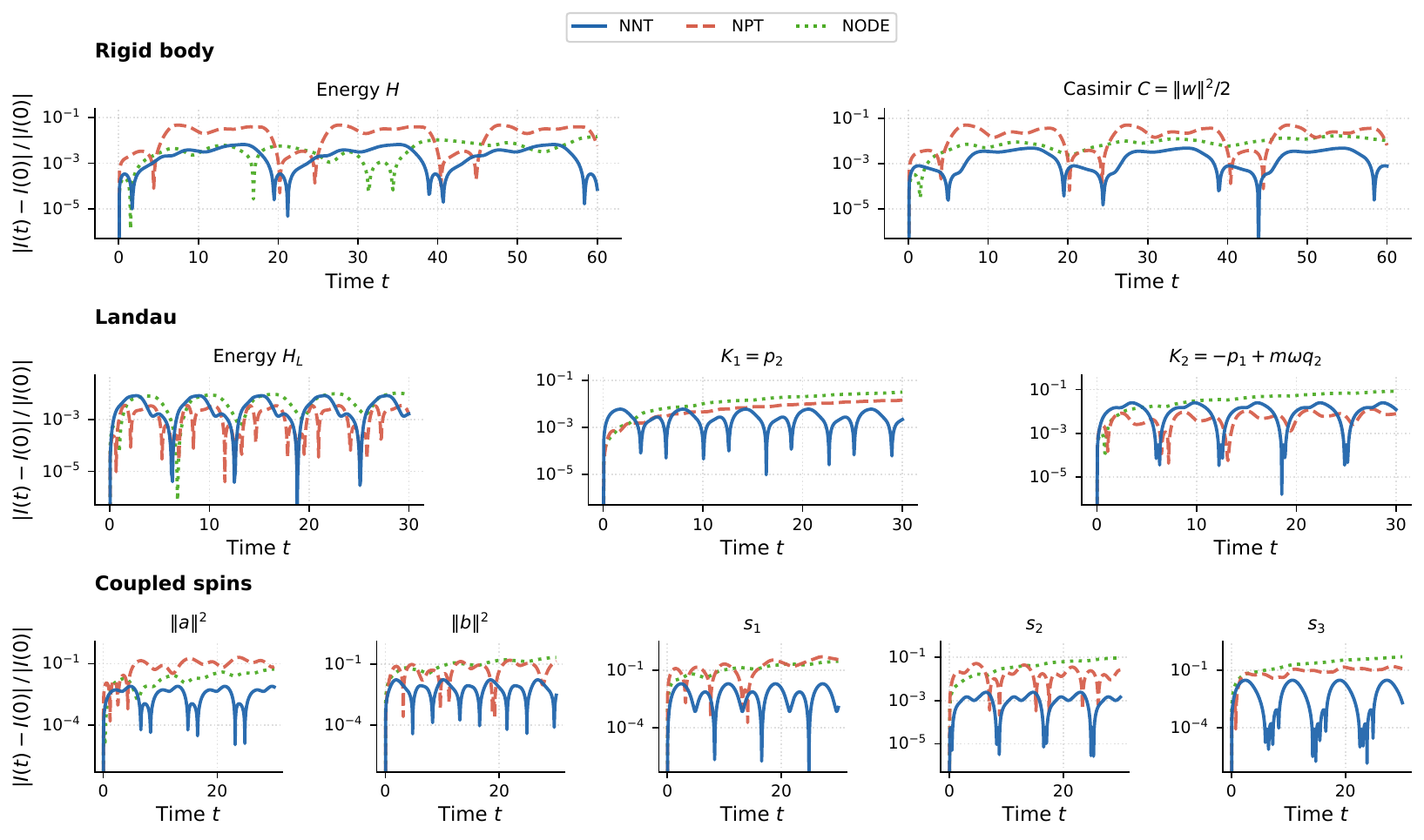}
  \caption{Instantaneous relative drift $|I(t)-I(0)|/|I(0)|$ of each
invariant tracked in Table~\ref{tab:results}, on a semilog scale,
along single-IC RK4 rollouts of the learned vector fields.
\emph{Rows, top to bottom:} rigid body — energy $H$ and Casimir
$C=\tfrac12\|w\|^2$, $T=60$; Landau — energy $H_L$ and cyclotron-centre
invariants $K_1,K_2$, $T=30$; coupled spins — the five functionally
independent invariants $\|a\|^2,\|b\|^2,s_1,s_2,s_3$ with $s=a+b$,
$T=30$ (the energy $H = a\!\cdot\!b$ is functionally dependent on these
and is omitted, matching Table~\ref{tab:results}). The time-mean of
each curve over $[0,10]$ reproduces the corresponding cell of
Table~\ref{tab:results}; the longer rollout horizons used here make
drift in the baselines visible. NNT typically tracks below NPT and NODE
on each invariant, consistent with its by-construction conservation of
all $n-1$ learned Hamiltonians. Per-IC envelopes across 20 random
initial conditions are deferred to the supplementary material.}

  \label{fig:driftSI}
\end{figure}

\begin{figure}[t]
  \centering
  \includegraphics[width=\linewidth]{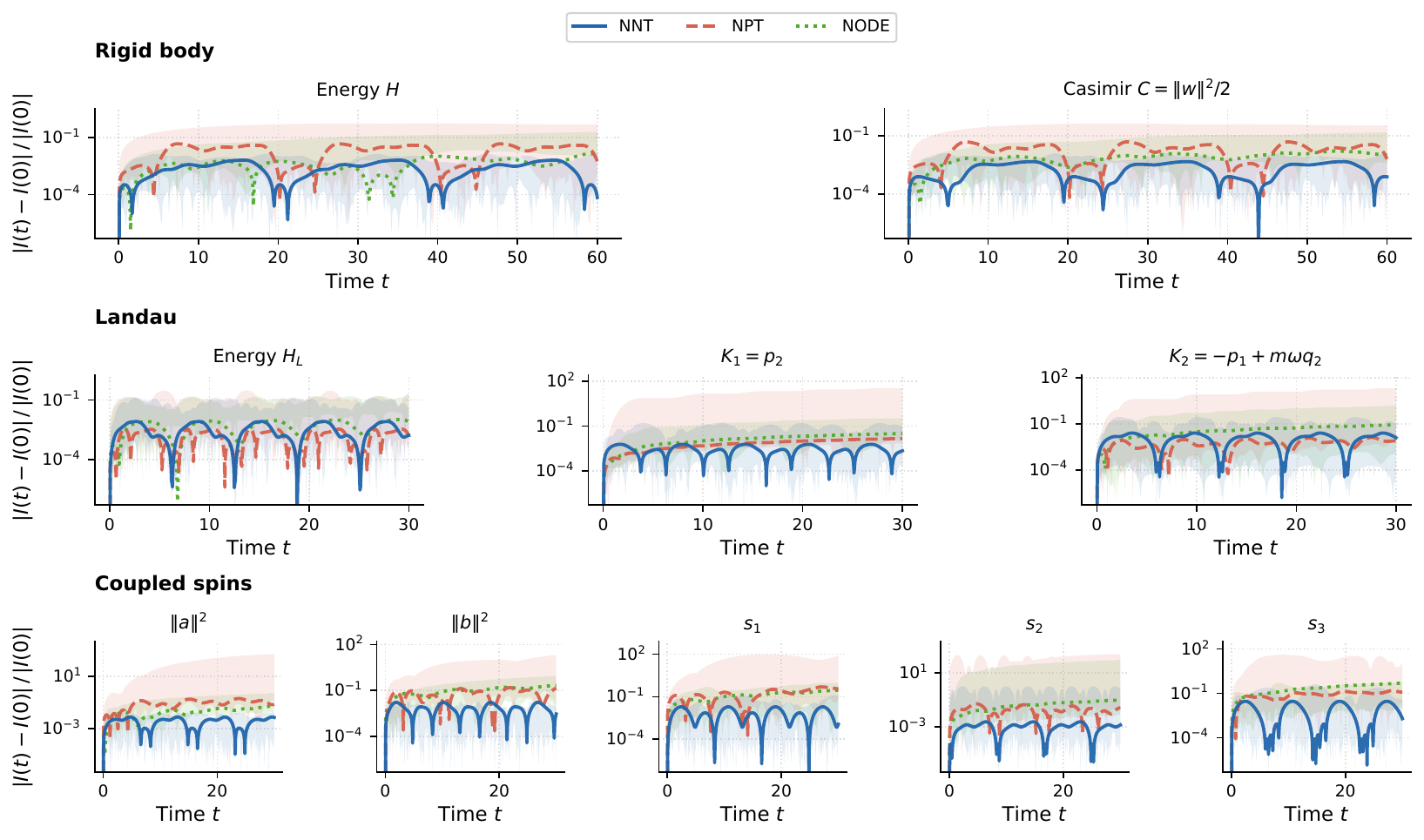}
  \caption{Envelopes of instantaneous relative drift $|I(t)-I(0)|/|I(0)|$ of each
invariant tracked in Table~\ref{tab:results}, on a semilog scale, across 20 random initial conditions using RK4 rollouts. 
\emph{Rows, top to bottom:} rigid body — energy $H$ and Casimir
$C=\tfrac12\|w\|^2$, $T=60$; Landau — energy $H_L$ and cyclotron-centre
invariants $K_1,K_2$, $T=30$; coupled spins — the five functionally
independent invariants $\|a\|^2,\|b\|^2,s_1,s_2,s_3$ with $s=a+b$,
$T=30$ (the energy $H = a\!\cdot\!b$ is functionally dependent on these
and is omitted, matching Table~\ref{tab:results}). We see the consistency of our method relative to the other baselines over a range of initial conditions.}
  \label{fig:driftSI2}
\end{figure}

Figures ~\ref{fig:driftSI} and ~\ref{fig:driftSI2} show the drift of conserved quantities. Figure ~\ref{fig:driftSI} provides additional context to the identical figure in the main text. Figure ~\ref{fig:driftSI2} further shows how the drift generalises across randomly selected initial conditions, showing the NNT is robust, and consistently improves upon the NPT and NODE on the same task. 

\end{document}